\documentclass[10pt,twocolumn,letterpaper]{article}

\usepackage[pagenumbers]{wacv}      

\usepackage{multirow}
\usepackage{comment}

\definecolor{wacvblue}{rgb}{0.21,0.49,0.74}
\usepackage[pagebackref,breaklinks,colorlinks,allcolors=wacvblue]{hyperref}

\def\wacvPaperID{1584} 
\def\confName{WACV}
\def\confYear{2027}

\title{HeteroGS: Heterogeneous GPU--DLA Acceleration for Real-Time 3D Gaussian Splatting on Edge Devices}

\author{
    Sewoong Park \quad Geonhui Lee \quad Yaesop Lee\thanks{Corresponding author.} \\
    Kwangwoon University \\
    Seoul, Republic of Korea \\
    {\tt\small blazeken@kw.ac.kr, gh2684@kw.ac.kr, yaesop@kw.ac.kr}
}

\begin{document}
\maketitle
\begin{abstract}
3D Gaussian Splatting (3DGS) represents 3D scenes using millions of explicit Gaussian primitives, enabling high-quality real-time novel view synthesis with superior efficiency compared to NeRF-based approaches. Despite its effectiveness, deploying 3DGS on resource-constrained embedded platforms remains challenging. A major bottleneck arises during rasterization, where sequential alpha-blending operations must be performed across all pixels covered by projected Gaussian primitives, resulting in substantial memory bandwidth consumption and pixel processing overhead that hinder real-time performance. To address this challenge, we propose a heterogeneous GPU–Deep Learning Accelerator (DLA) pipeline for real-time 3DGS on embedded platforms. The proposed framework reduces rasterization workload through low-resolution rendering while preserving image quality using asynchronous DLA-based super-resolution. To further improve execution efficiency, we introduce low-level renderer optimizations that reduce framework overhead, improve memory utilization, and enable efficient overlap between rendering and super-resolution inference. Furthermore, zero-copy memory binding and asynchronous pipelining minimize communication overhead and maximize hardware utilization across the GPU and DLA. Experimental results on an NVIDIA Jetson AGX Orin demonstrate that our method outperforms LightGaussian, a representative optimization-based 3DGS acceleration method, by up to 2.76× in rendering throughput while maintaining comparable rendering quality.
\end{abstract}

%
%

\section{Introduction}

3D Gaussian Splatting (3DGS) has emerged as a leading technique for real-time novel view synthesis, offering significant advantages over Neural radiance fields (NeRF)-based methods in rendering speed and visual fidelity~\cite{kerbl20233d}. However, deploying 3DGS on resource-constrained embedded platforms remains challenging because compute capability, memory bandwidth, and power budgets are tightly limited, making low-latency 3D scene rendering difficult to achieve~\cite{du2026mobilegs,lee2024gscore,lin2025metasapiens}. As immersive applications such as augmented reality~\cite{Matsuki_2024_CVPR,li2022rtnerf}, autonomous navigation~\cite{zhou2024drivinggaussian}, and robotics~\cite{keetha2024splatam,chen2023mobilenerf} increasingly require real-time on-device scene rendering, improving the efficiency of 3DGS on embedded platforms has become an important research challenge~\cite{lee2024gscore}.

The primary computational bottleneck of 3DGS lies in rasterization, where projected Gaussian primitives are sequentially alpha-blended across all covered pixels. As rendering resolution increases, the number of pixel-level blending operations grows rapidly, resulting in substantial computation and memory bandwidth overhead on embedded platforms. Existing approaches primarily improve rendering efficiency by reducing the rasterization workload through Gaussian pruning or renderer optimization. While effective, these methods continue to rely solely on GPU acceleration, leaving dedicated hardware accelerators available on modern embedded platforms largely underutilized.

To address this limitation, we leverage the Deep Learning Accelerator (DLA)~\cite{nvidia_dla_blog}, a dedicated neural inference engine that operates independently of the GPU. We partition the rendering pipeline across the GPU and the DLA, where the GPU performs low-resolution rasterization at 0.5× scale, reducing the number of processed pixels by a factor of four, while the DLA concurrently executes a super-resolution network to restore the original resolution. This heterogeneous execution enables both processors to operate simultaneously, effectively hiding super-resolution inference latency within GPU rasterization time and improving overall rendering throughput.

Realizing this heterogeneous pipeline on real hardware requires solving three non-trivial engineering challenges. First, conventional super-resolution networks are not fully compatible with DLA execution because operations such as bilinear interpolation, sigmoid activation, and grouped convolution either fall back to the GPU or incur significant latency penalties. We address this by designing a hardware-aware super-resolution (SR) network based on reparameterized multi-branch convolutions that merge into a single 3×3 convolution at deployment, enabling complete execution on the DLA without GPU fallback~\cite{ding2021repvgg,wang2022repsr,Zhang2021ecbsr}. Second, naively downscaling 3DGS renderings introduces a domain mismatch between training and deployment, as bicubic downsampling fails to reproduce the aliasing characteristics of the 3DGS rasterizer. We resolve this by rendering the low-resolution (LR) training images directly with Mipmap-GS~\cite{li2025mipmap}, allowing the SR network to learn the degradation introduced by our downsampled rasterization stage. Third, communication overhead between the GPU and the DLA can negate the benefits of workload partitioning. We eliminate this overhead through zero-copy memory binding~\cite{kim2022demand}, enabling both processors to share physical memory without explicit device-to-device copies.

We propose \textbf{HeteroGS}, a hardware-aware heterogeneous rendering framework for efficient 3DGS on embedded platforms. Its key technical contributions are summarized as follows:

\begin{itemize}

\item Eliminate framework overhead through low-level renderer optimization for efficient GPU execution.

\item Reduce rasterization workload through reduced-resolution rendering and joint spatial-opacity culling.

\item Enable DLA-native super-resolution through hardware-aware network design and domain-matched training.

\item Improve heterogeneous execution efficiency through zero-copy memory binding and asynchronous pipelining.

\item Demonstrate state-of-the-art rendering throughput while maintaining competitive rendering quality on embedded platforms.

\end{itemize}

\begin{figure*}[t]
  \centering
  \includegraphics[width=\linewidth]{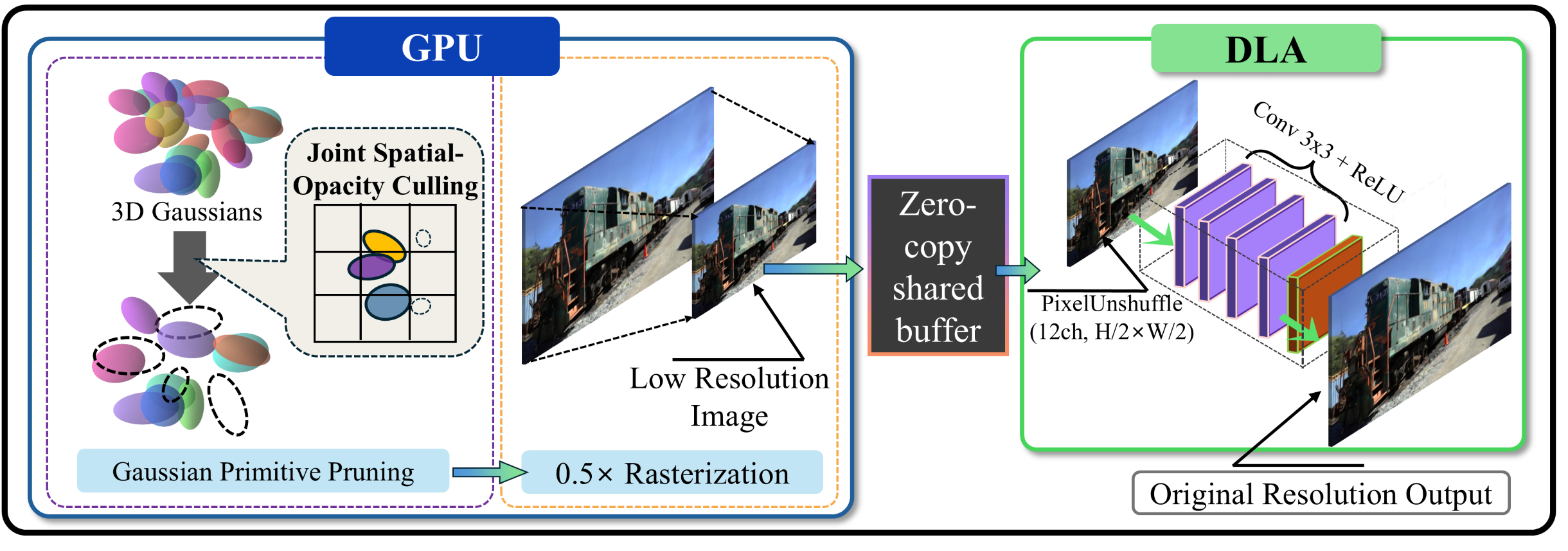}
  \caption{Overview of HeteroGS. The GPU performs joint spatial-opacity culling — discarding Gaussian primitives whose projected radius and opacity fall below predefined thresholds — followed by downsampled-resolution rasterization at $0.5\times$ scale. The resulting frame is passed to the DLA via zero-copy buffer sharing, where the SR network restores full resolution while the GPU concurrently processes the next frame.}
  \label{fig:pipeline}
\end{figure*}
\section{Related Work}

\subsection{3D Gaussian Splatting and Efficiency}

NeRF~\cite{mildenhall2020nerf} have demonstrated remarkable quality in novel view synthesis, but rely on costly volumetric sampling along each ray, making real-time rendering difficult. 3D Gaussian Splatting (3DGS)~\cite{kerbl20233d} achieves real-time novel view synthesis by rendering anisotropic Gaussian primitives through a tile-based rasterization pipeline. However, the rasterizer must perform sequential alpha-blending across all pixels covered by each projected primitive, that hinder real-time performance on resource-constrained edge platforms.

To reduce this burden, pruning-based methods eliminate low-contribution Gaussian primitives to reduce rasterization cost. LightGaussian~\cite{fan2023lightgaussian} introduces a global significance score to identify and prune redundant Gaussians, achieving over 15$\times$ compression while maintaining rendering quality. PUP-GS~\cite{HansonTuPUP3DGS} computes a sensitivity score as a second-order approximation of the reconstruction error with respect to each Gaussian's spatial parameters, pruning 90\% of Gaussians and accelerating rendering by 3.56$\times$. Compact3DGS~\cite{lee2024compact} learns a binary mask to remove unnecessary primitives during optimization. Mini-Splatting~\cite{fang2024minisplatting} employs importance-based sampling rather than hard thresholding to avoid excessive pruning in locally dense regions. More recently, fragment-level pruning~\cite{ye2024sparser} targets per-pixel overdraw rather than primitive count, adaptively truncating low-contribution fragments during rasterization and achieving a 1.71$\times$ speedup on the NVIDIA Jetson Orin NX.

\subsection{Super-Resolution for Efficient Rendering}

Single-image super-resolution (SR) enables high-resolution output from low-resolution input through learned upsampling. ESPCN~\cite{shi2016espcn} introduced sub-pixel convolution (PixelShuffle), which rearranges feature channels into spatial dimensions for efficient upsampling without transposed convolutions. EDSR~\cite{lim2017edsr} advanced reconstruction quality through deeper residual networks and channel attention. For hardware-efficient deployment, RepVGG~\cite{ding2021repvgg} proposed structural reparameterization, decoupling a multi-branch training topology from a plain single-branch inference architecture. Building on this, RepSR~\cite{wang2022repsr} and ECBSR~\cite{Zhang2021ecbsr} applied reparameterization specifically to SR networks, achieving competitive quality with significantly reduced inference cost.

However, existing SR architectures are designed for GPU execution and are incompatible with the operational constraints of accelerators such as the DLA. Operations including bilinear interpolation, sigmoid activations, and grouped convolutions are either unsupported or inefficient on DLA hardware, necessitating hardware-aware network design for full accelerator offloading.

\subsection{Anti-Aliasing in 3D Gaussian Splatting}

3DGS renders scenes from a fixed set of training viewpoints, and its Gaussian primitives are not inherently adaptive to scale changes. When rendered at lower resolutions or from distant viewpoints, aliasing artifacts emerge as the projected size of primitives falls below the pixel footprint. Several methods have addressed this issue by incorporating scale-aware representations. Mip-Splatting~\cite{yu2024mipsplatting} introduces filters to constrain the maximum sampling frequency of Gaussian primitives, mitigating aliasing at the cost of modifying the training procedure. 

Multi-Scale 3DGS~\cite{yan2024multiscale} represents scenes with Gaussians at multiple scales, enabling adaptive primitive selection for different sampling conditions. Mipmap-GS~\cite{li2025mipmap} takes a complementary approach by designing scale-specific pseudo ground-truth and a scale-consistency guidance loss, allowing Gaussian primitives to self-adjust their properties across scales. In our work, we leverage Mipmap-GS to generate anti-aliased downsampled-resolution rendering images for SR network training. 
\section{Preliminaries}

\subsection{3D Gaussian Splatting}

3D Gaussian Splatting (3DGS)~\cite{kerbl20233d} represents a scene as a set of $N$ anisotropic Gaussian primitives $\{\mathcal{G}_i\}_{i=1}^{N}$, each parameterized by a 3D mean position $\boldsymbol{\mu}_i \in \mathbb{R}^3$, a 3D covariance matrix $\boldsymbol{\Sigma}_i \in \mathbb{R}^{3\times3}$, an opacity $\alpha_i \in [0,1]$, and spherical harmonic coefficients encoding view-dependent color.

During rendering, each Gaussian is projected onto the image plane via a local affine approximation of the perspective projection~\cite{zwicker2001ewa}, yielding a 2D covariance $\boldsymbol{\Sigma}'_i$. The screen-space extent of each primitive is determined by the eigenvalues $\lambda_1, \lambda_2$ of $\boldsymbol{\Sigma}'_i$:

\begin{equation}
r_i = \lceil 3\sqrt{\max(\lambda_1, \lambda_2)} \rceil
\label{eq:radius}
\end{equation}

\noindent where $r_i$ is the projected radius in pixels. The final pixel color $\mathbf{C}$ is computed by alpha-compositing the $K$ Gaussians overlapping each pixel in depth-sorted order:

\begin{equation}
\mathbf{C} = \sum_{k=1}^{K} \mathbf{c}_k \alpha_k \prod_{j=1}^{k-1}(1 - \alpha_j)
\label{eq:alpha}
\end{equation}

\noindent where $\mathbf{c}_k$ is the view-dependent color of the $k$-th Gaussian. This per-pixel accumulation over potentially hundreds of overlapping primitives constitutes the primary computational bottleneck on resource-constrained hardware.

\subsection{Deep Learning Accelerator}

The Deep Learning Accelerator (DLA) is a fixed-function hardware unit embedded in NVIDIA Jetson AGX series SoCs~\cite{nvidia_jetson_orin_brief}, designed for energy-efficient INT8 inference. The DLA operates as a physically independent processor with its own execution pipeline, enabling concurrent execution with the GPU without sharing compute resources.

However, the DLA supports only a restricted set of operations. Bilinear interpolation and sigmoid activations are unsupported, and grouped convolutions incur significant performance penalties~\cite{nvidia_trt_dla_restrictions}. Network architectures intended for full DLA offloading must be designed within these constraints to avoid falling back to GPU execution. These hardware limitations directly motivate the design choices described in Sec.~\ref{sec:sr}.

\subsection{GPU Execution Bottleneck Analysis}

To quantify the rendering bottleneck on embedded hardware, we profile the reference implementation of 3DGS~\cite{kerbl20233d} and our low-level optimized rendering pipeline using NVIDIA Nsight Systems on the Jetson AGX Orin. Table~\ref{tab:profile} summarizes the GPU execution breakdown.

\begin{table}[h]
\centering
\small
\caption{GPU execution breakdown on the Jetson AGX Orin (Tanks \& Temples train scene, 1.0$\times$ resolution). PyTorch framework overhead accounts for 18.9\% of total GPU time in the reference implementation, which is eliminated in our low-level optimized pipeline.}
\label{tab:profile}
\begin{tabular}{lcc}
\hline
Execution Phase & Reference Impl. & Ours \\
\hline
Rasterization \& Preprocessing & 60.0\% & 77.2\% \\
Radix Sort & 15.6\% & 21.4\% \\
PyTorch Framework Overhead & 18.9\% & 0.0\% \\
Memory Copy & 5.5\% & 1.4\% \\
\hline
Overall FPS & 29.5 & 54.0 \\
\hline
\end{tabular}
\end{table}

These profiling results confirm that rasterization is the dominant bottleneck; proportional increases in other phases reflect relative redistribution after framework overhead elimination.


\section{Method}

\subsection{System Overview}

We propose a heterogeneous GPU--DLA pipeline that partitions the 3DGS rendering workload across the two available on-chip accelerators of the Jetson AGX Orin. The GPU performs low-resolution rasterization with primitive culling, producing a downsampled frame that is submitted directly to the DLA via a shared buffer. The DLA asynchronously executes a dedicated super-resolution network to restore the original resolution, while the GPU proceeds with the next frame in parallel. Cross-processor data transfer is eliminated through direct buffer sharing, and a sliding-window synchronization mechanism ensures pipeline correctness without blocking either processor. The following subsections describe each component in detail.

\subsection{Hardware-Aware Rendering Backend}
\label{sec:backend}

The reference implementation of 3DGS~\cite{kerbl20233d} relies on PyTorch for GPU execution, which introduces substantial framework overhead on embedded hardware. Profiling with NVIDIA Nsight Systems reveals that PyTorch tensor operations and framework dispatch account for 18.9\% of total GPU time on the Jetson AGX Orin, leaving only 60.0\% for the core rasterization workload. To eliminate this overhead, we develop a low-level optimized rendering pipeline with direct CUDA kernel invocations, reducing framework overhead to 0.0\% and increasing the rasterizer's share of GPU time to 77.2\%.

Beyond framework elimination, we introduce two additional optimizations. First, all intermediate GPU buffers (\textit{geometry}, \textit{bin}, and \textit{image} buffers) are pre-allocated at renderer initialization with a fixed capacity of 512 MB each, replacing per-frame \texttt{cudaMalloc}/\texttt{cudaFree} calls with persistent reuse. Second, the render target is allocated as a cuDLA-registered buffer, preparing the renderer for direct integration with the heterogeneous pipeline described in Sec.~\ref{sec:pipeline}.

\subsection{Low-Resolution Rasterization and Primitive Culling}

To further reduce rasterization cost, we downsample the rendering resolution by a factor of 0.5$\times$, reducing the total pixel count by a factor of four and proportionally decreasing the alpha-blending workload. The resulting low-resolution output is subsequently restored to full resolution by the DLA super-resolution network described in Sec.~\ref{sec:sr}.

Prior to rasterization, we apply a two-stage primitive culling mechanism to discard Gaussian primitives that contribute negligibly to the rendered image. The first stage employs a joint condition that filters out primitives only if their projected screen-space radius falls below a specific radius threshold and their opacity simultaneously falls below a small-primitive opacity threshold. This design specifically targets geometrically small and near-transparent Gaussians. The second stage applies a global absolute opacity threshold, immediately discarding any primitive whose opacity falls below this baseline regardless of its projected screen-space size.

We find that this absolute opacity threshold serves as the most effective lever for throughput optimization. Because it filters near-transparent Gaussians uniformly across the entire scene, increasing the baseline threshold from 0.005 to 0.05 eliminates a substantial fraction of redundant primitives. This yields dramatic throughput gains of 25--37\% on Deep Blending~\cite{deepblending} scenes while maintaining a high baseline visual fidelity, as further evaluated in Sec.~\ref{sec:ablation}.

\begin{figure}[t]
  \centering
  \includegraphics[width=\linewidth]{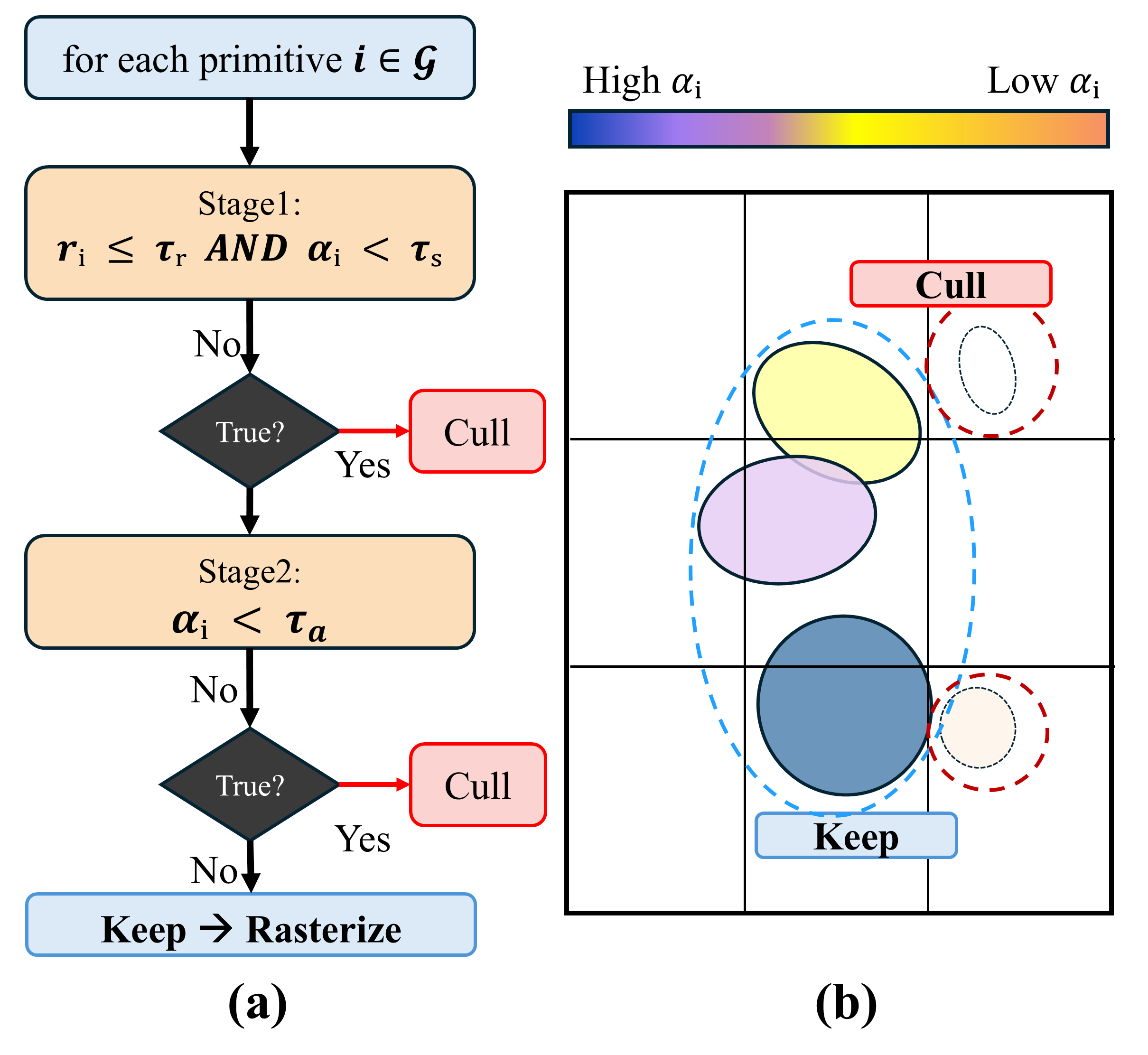}
\caption{Two-stage joint spatial-opacity culling. Both stages are evaluated in the preprocessing kernel after projection, so culled primitives are excluded before tile assignment and incur no sorting or blending cost.}
  \label{fig:culling}
\end{figure}

As illustrated in Fig.~\ref{fig:culling}, \textbf{(a)} Stage 1 culls primitives satisfying both $r_i \leq \tau_r$ (small projected radius) and $\alpha_i < \tau_s$ (low opacity); Stage 2 culls any primitive with $\alpha_i < \tau_a$ regardless of projected size. \textbf{(b)} Color encodes per-primitive opacity $\alpha_i$ (dark blue: high, yellow/orange: low). Dashed blue circles denote kept primitives; dashed red circles denote culled primitives.

\subsection{DLA-Aware Super-Resolution Network}
\label{sec:sr}

\paragraph{Hardware Constraints.}
The DLA is a physically independent processor that can run concurrently with the GPU~\cite{nvidia_dla_blog}. However, unsupported layers are automatically offloaded to the GPU~\cite{jeong2022tensorrt_jetson}, which introduces synchronization overhead and disrupts the asynchronous overlap required by our pipeline. Specifically, operations such as bilinear interpolation and non-standard activations (e.g., sigmoid) trigger GPU fallback, stalling the DLA execution stream and forcing serialization between the two processors, while grouped convolutions incur severe throughput penalties due to low MAC utilization. Accordingly, the deployed SR network consists exclusively of $3\times3$ convolutions and ReLU activations. Beyond compatibility, this constraint also benefits inference efficiency, as the DLA executes INT8 $3\times3$ convolutions at peak hardware utilization without scheduling overhead.

\paragraph{Network Architecture.}
We adopt a PixelUnshuffle--Conv--PixelShuffle structure~\cite{shi2016espcn}. Prior to DLA execution, a dedicated CUDA preprocessing kernel performs PixelUnshuffle with a fixed factor of $s=2$, folding the 3-channel low-resolution input $\mathbf{x} \in \mathbb{R}^{3 \times H \times W}$ into a 12-channel spatially downsampled tensor:

\begin{equation}
\mathbf{x}' = \text{PixelUnshuffle}(\mathbf{x},\ 2) \in \mathbb{R}^{12 \times H/2 \times W/2}
\label{eq:unshuffle}
\end{equation}

\noindent The values are then quantized to INT8 as follows:

\begin{equation}
\hat{x} = \lfloor \text{clamp}(x,\ 0,\ 1) \cdot 127.45 \rfloor_{\text{int8}}
\label{eq:quant}
\end{equation}

\noindent where truncation (C-style cast) is applied after multiplication. The DLA then executes four sequential Conv $3\times3$ + ReLU layers with 64 channels, followed by a final Conv $3\times3$ that expands the channel dimension for PixelShuffle upsampling by a factor of 4, restoring the full-resolution output. The final high-resolution(HR) image is composed as:

\begin{equation}
\hat{I}_{HR} = \mathrm{clamp}\big(\mathrm{PixelShuffle}(f(\mathbf{x}'), 4) + \uparrow_{2}(I_{LR}),\ 0,\ 1\big)
\label{eq:sr}
\end{equation}

\noindent where $\uparrow_{2}(I_{LR})$ denotes $2\times$ bilinear upsampling of the low-resolution input and $f(\cdot)$ represents the DLA convolutional network. PixelShuffle, bilinear upsampling, and the residual addition are performed by a lightweight CUDA post-processing kernel on the GPU, so that the DLA executes only convolution and ReLU layers without GPU fallback.

\begin{figure}[t]
  \centering
  \includegraphics[width=\linewidth]{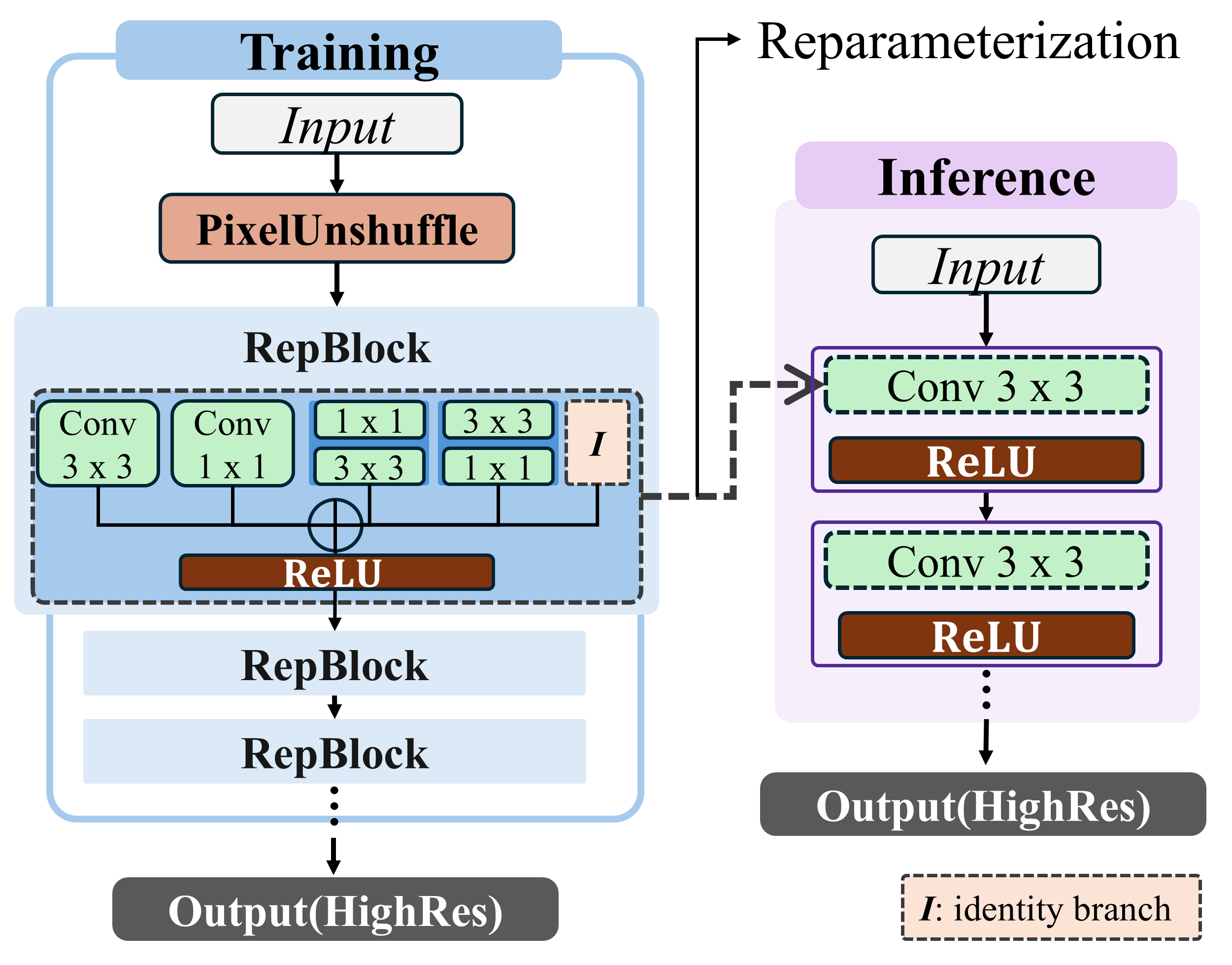}
  \caption{RepBlock structure. \textbf{(Training)} Five parallel branches are summed element-wise and passed through ReLU. \textbf{(Inferencing)} All branches are merged into a single $3\times3$ Conv via structural reparameterization, producing a plain Conv + ReLU block fully compatible with DLA execution constraints. This block is repeated $\times4$ in the SR network.}
  \label{fig:repblock}
\end{figure}

Each convolutional block is implemented using a multi-branch RepBlock during training, comprising five parallel branches: $3\times3$ Conv, $1\times1$ Conv, sequential $1\times1 \rightarrow 3\times3$, sequential $3\times3 \rightarrow 1\times1$, and identity. The multi-branch topology enriches gradient flow during training, improving reconstruction quality without increasing inference cost. At deployment, all branches are merged into a single $3\times3$ Conv via structural reparameterization~\cite{ding2021repvgg}, eliminating multi-branch overhead and producing a plain Conv + ReLU sequence fully compatible with DLA execution constraints. The merged kernel is mathematically equivalent to the training-time multi-branch output, incurring zero quality loss from reparameterization. Fig.~\ref{fig:repblock} illustrates both the training and deployment configurations.

\paragraph{Domain-Matched Training.}
Unlike standard super-resolution approaches, bicubic interpolation often leads to blurring artifacts ~\cite{yu2024gaussiansr}. Moreover, vanilla 3DGS optimization with low-resolution inputs fails to produce high-quality results, suffering from needle-like artifacts during high-resolution rendering. To close this domain gap, we generate the LR training images using Mipmap-GS~\cite{li2025mipmap}, which produces anti-aliased renderings at 0.5× resolution. This ensures the SR network learns to recover precisely the degradations introduced by our downsampled rasterization stage.
\subsection{Heterogeneous Asynchronous Pipeline}
\label{sec:pipeline}
\paragraph{Zero-Copy Buffer Sharing.}
To eliminate data transfer overhead between the GPU and DLA, the render target is allocated as a cuDLA-registered GPU buffer. The GPU rasterizer writes each low-resolution frame directly into this buffer, and the DLA reads from the same physical memory location without any explicit device-to-device copy. This design removes memcpy latency from the critical path, ensuring that the data transfer overhead does not erode the throughput gains achieved by pipeline partitioning.

\begin{figure}[t]
  \centering
  \includegraphics[width=\linewidth]{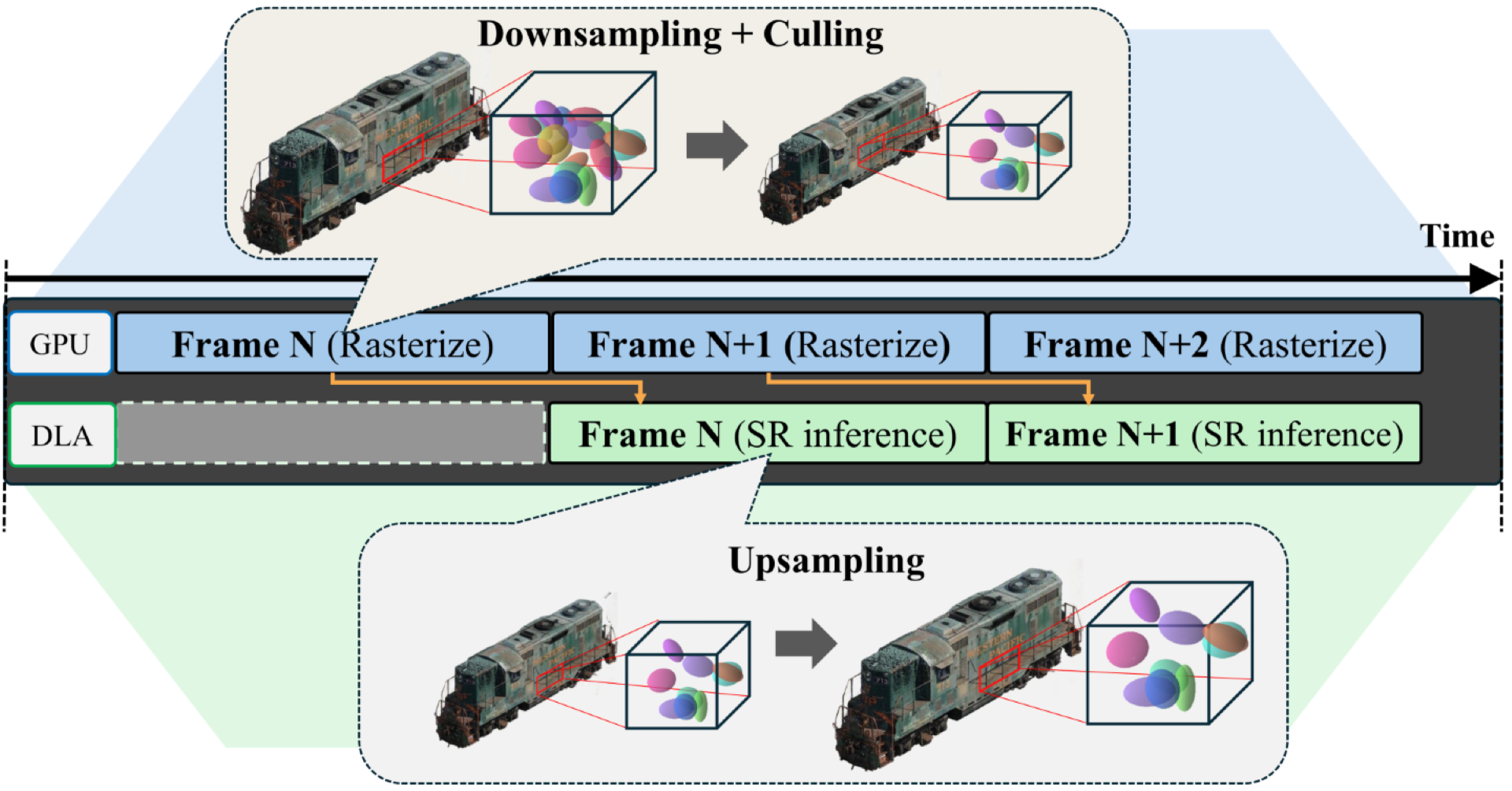}
  \caption{Asynchronous frame pipelining. GPU rasterization of frame $N+1$ overlaps with DLA super-resolution inference on frame $N$, effectively hiding DLA inference latency within GPU rasterization time.}
  \label{fig:timeline}
\end{figure}

\paragraph{Asynchronous Frame Pipelining.}
\label{sec:pipelining}
GPU and DLA execute on separate hardware units and can operate concurrently without contention. We exploit this by overlapping GPU culling and rasterization of frame $N$ with DLA super-resolution inference on frame $N-1$. A dedicated DLA worker thread submits frames to the DLA asynchronously, allowing the GPU rendering loop to proceed without waiting for SR completion. This overlap is maintained continuously across frames, effectively hiding DLA inference latency within GPU rasterization time (Fig.~\ref{fig:timeline}).

\begin{figure}[t]
  \centering
  \includegraphics[width=\linewidth]{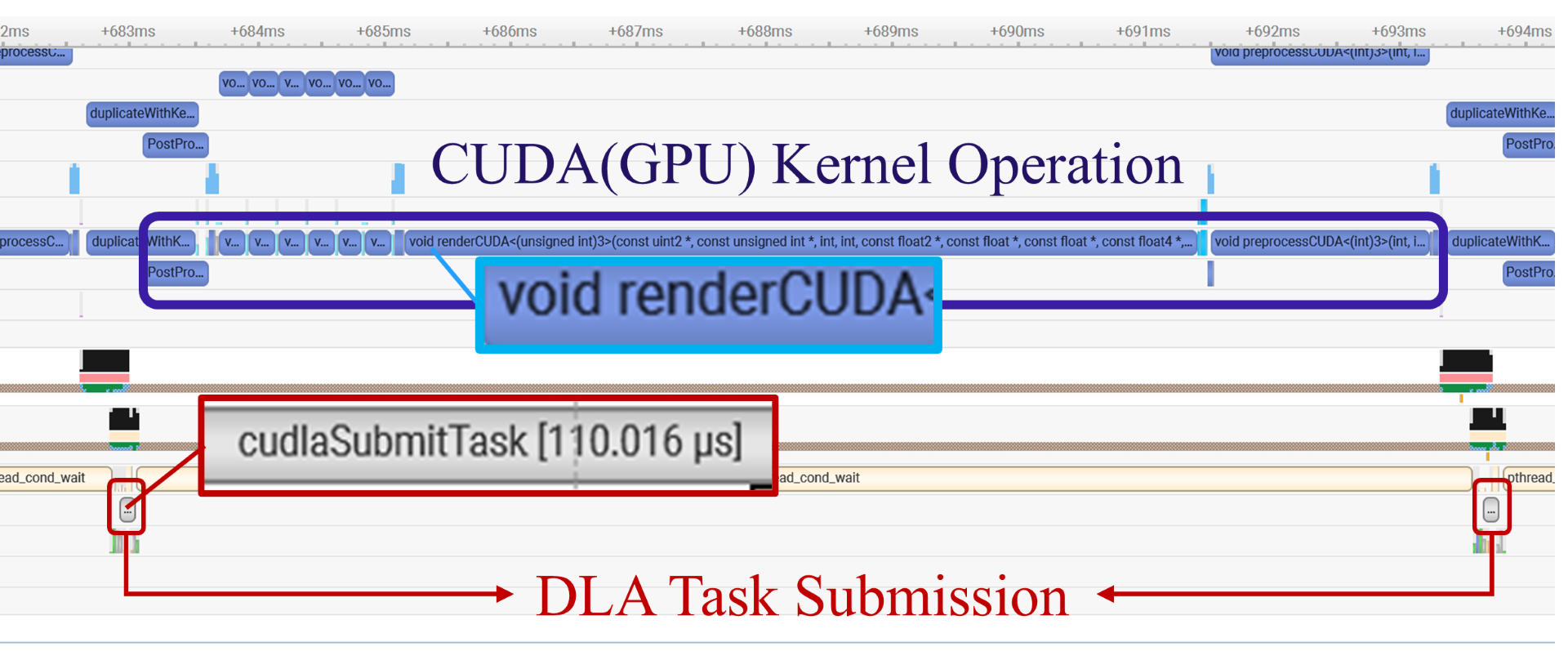}
  \caption{Nsight Systems profiling trace of concurrent GPU--DLA execution on the Jetson AGX Orin. Blue box: \texttt{renderCUDA} kernels on the GPU. Red box: SR inference submission via \texttt{cudlaSubmitTask}.}
  \label{fig:cudla_trace}
\end{figure}

\paragraph{Hardware-Level Pipeline Verification via cuDLA Trace.}
As illustrated in Fig.~\ref{fig:cudla_trace}, the Nsight Systems trace captured on the Jetson AGX Orin confirms hardware-level concurrency between the GPU and DLA. The GPU continuously executes \texttt{renderCUDA} kernels (blue box) across the entire profiling window, while the DLA worker thread independently submits SR inference via the non-blocking \texttt{cudlaSubmitTask} interface with a minimal API overhead of $110.016\,\mu\text{s}$. Between submissions, the DLA worker thread remains idle, confirming that it does not block or interfere with the GPU rendering loop. This empirical trace directly validates that our heterogeneous pipeline achieves complete hardware-level overlap without resource contention or serialization stalls.

\paragraph{Sliding-Window Synchronization.}
To prevent the GPU from overwriting buffers that the DLA has not yet consumed, we maintain a circular buffer pool of 32 slots with a sliding-window synchronization mechanism based on CUDA events. The GPU is throttled when the frame index gap between the two processors exceeds the window size $W$:

\begin{equation}
i_{GPU} - i_{DLA} < W, \quad W = 32
\label{eq:sliding}
\end{equation}

\noindent This ensures memory consistency without imposing synchronization barriers in the common case. This mechanism allows the pipeline to sustain full parallel utilization of both processors under steady-state operation. Combined with 0.5$\times$ rasterization and DLA-based SR, the complete heterogeneous pipeline improves end-to-end rendering throughput from 54 FPS (our renderer at 1.0$\times$ resolution) to 108 FPS on the Tanks \& Temples~\cite{tanks_and_temples} Train scene.
\begin{table*}[t]
\centering
\small
\setlength{\tabcolsep}{4pt}
\caption{Quantitative comparison averaged per dataset on the NVIDIA Jetson AGX Orin. Tanks \& Temples (Train, Truck)~\cite{tanks_and_temples}. Deep Blending (DrJohnson, Playroom)~\cite{deepblending}. Mip-NeRF 360 (Bonsai, Counter, Room, Kitchen, Stump, Treehill, Flowers)~\cite{barron2022mipnerf360unboundedantialiased}. All metrics are scene-averaged. \textbf{Bold} indicates best per column per dataset group.}

\label{tab:main}
\begin{tabular}{l cccc cccc cccc}
\hline
& \multicolumn{4}{c}{Tanks \& Temples~\cite{tanks_and_temples}} & \multicolumn{4}{c}{Deep Blending~\cite{deepblending}} & \multicolumn{4}{c}{Mip-NeRF 360~\cite{barron2022mipnerf360unboundedantialiased}} \\
\cmidrule(lr){2-5}\cmidrule(lr){6-9}\cmidrule(lr){10-13}
Method & FPS$\uparrow$ & PSNR$\uparrow$ & SSIM$\uparrow$ & LPIPS$\downarrow$
      & FPS$\uparrow$ & PSNR$\uparrow$ & SSIM$\uparrow$ & LPIPS$\downarrow$
      & FPS$\uparrow$ & PSNR$\uparrow$ & SSIM$\uparrow$ & LPIPS$\downarrow$ \\
\hline
3DGS~\cite{kerbl20233d}
  & 20.54 & 23.63 & \textbf{0.846} & \textbf{0.178}
  & 14.62 & \textbf{29.46} & \textbf{0.903} & \textbf{0.243}
  & 18.02 & \textbf{27.63} & \textbf{0.814} & \textbf{0.233} \\
LightGaussian~\cite{fan2023lightgaussian}
  & 57.57 & 23.67 & 0.839 & 0.198
  & 38.34 & 29.34 & 0.902 & 0.251
  & 37.54 & 27.52 & 0.809 & 0.246 \\
PUP-GS~\cite{HansonTuPUP3DGS}
  & 118.72 & 22.48 & 0.785 & 0.263
  & 101.25 & 29.30 & 0.897 & 0.259
  & 59.88 & 27.06 & 0.790 & 0.280 \\
\hline
Ours (w/o Culling)
  & 76.05 & \textbf{23.68} & 0.801 & 0.249
  & 74.75 & 29.21 & 0.896 & 0.255
  & 69.64 & 26.54 & 0.764 & 0.287 \\
Ours (Culling low)
  & 106.45 & 22.25 & 0.767 & 0.274
  & 81.15 & 29.16 & 0.895 & 0.256
  & 83.40 & 25.49 & 0.741 & 0.303 \\
\textbf{Ours (Culling high)}
  & \textbf{141.60} & 21.49 & 0.757 & 0.282
  & \textbf{105.69} & 29.06 & 0.891 & 0.257
  & \textbf{100.23} & 25.12 & 0.731 & 0.308 \\
\hline
\end{tabular}
\end{table*}

\begin{figure*}[t]
\centering
\includegraphics[width=0.965\linewidth]{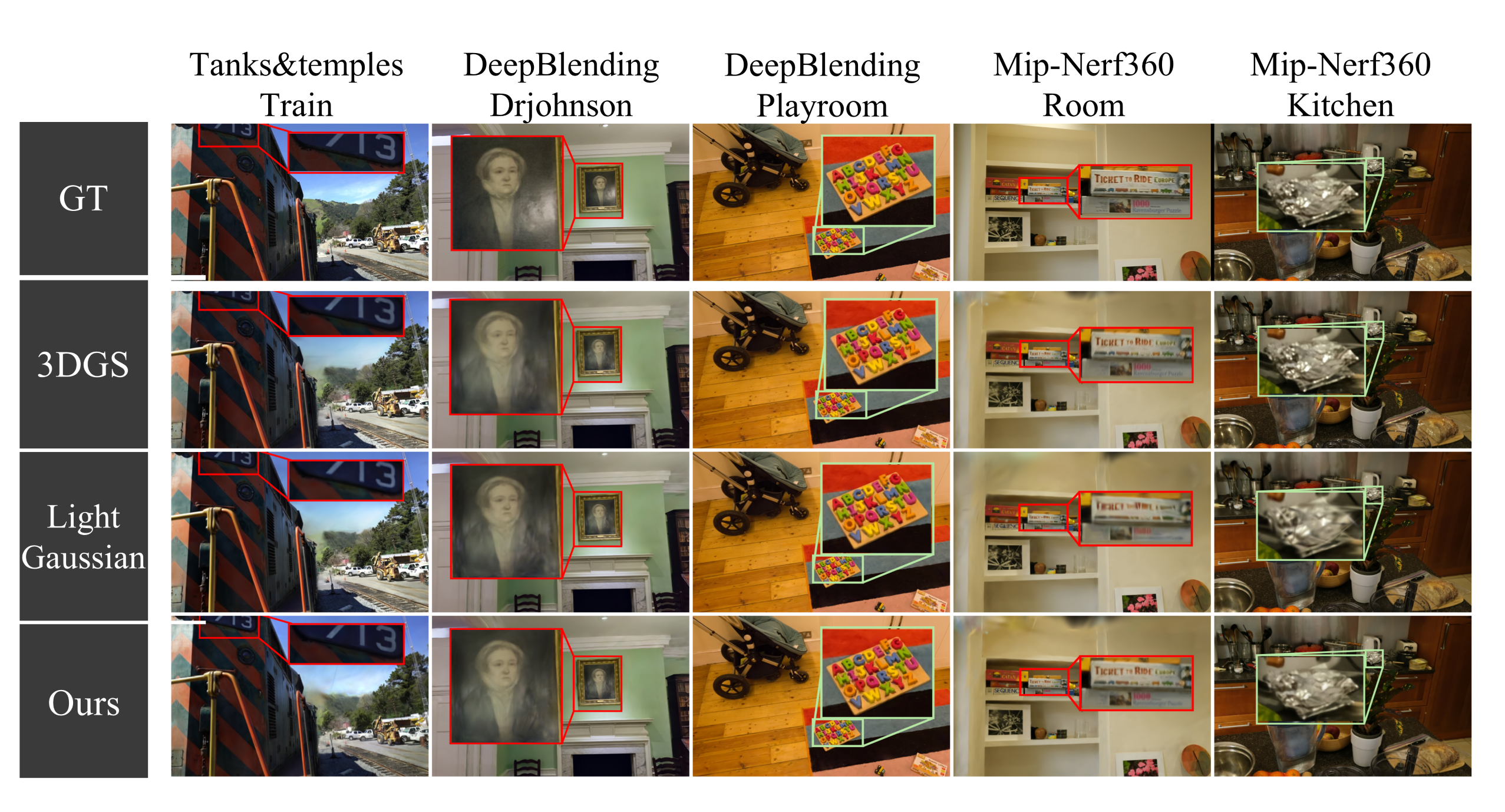}
\caption{\textbf{Qualitative comparison across evaluated benchmarks.} From top to bottom: GroundTruth(GT), 3DGS implementation, LightGaussian, and our proposed heterogeneous pipeline. Zoom-in patches show that our pipeline preserves fine details comparable to 3DGS, such as the box text in Room and the specular foil texture in Kitchen, whereas LightGaussian exhibits noticeable blur in these regions.}
\label{fig:qualitative}
\end{figure*}

\section{Experiments}

\subsection{Experimental Setup}

\textbf{Implementation Details.}
The GPU rasterizes at $0.5\times$ resolution. The SR network is deployed on the DLA in INT8 precision after structural reparameterization. All reported FPS values reflect end-to-end pipeline throughput including rasterization, culling, DLA inference, and output composition. 
We evaluate two culling configurations: \textit{Culling low} ($\tau_r{=}3.0$, $\tau_s{=}0.5$, $\tau_a{=}0.005$) and \textit{Culling high} ($\tau_r{=}3.0$, $\tau_s{=}0.5$, $\tau_a{=}0.05$), representing conservative and high-throughput opacity filtering respectively. All experiments are performed with GPU and memory clocks fixed via \texttt{jetson\_clocks} to ensure reproducible measurements. System power consumption is measured using \texttt{tegrastats}.

\textbf{Datasets and Metrics.}
We evaluate our method on three widely used benchmarks: Tanks \& Temples~\cite{tanks_and_temples}, Deep Blending~\cite{deepblending}, and Mip-NeRF 360~\cite{barron2022mipnerf360unboundedantialiased}.
We also report rendering throughput in frames per second (FPS), measured as the average over all test views per scene. Visual fidelity is evaluated using PSNR, SSIM, and LPIPS computed against ground-truth images.

\textbf{Baseline.}
We compare against the reference 3DGS implementation~\cite{kerbl20233d} and LightGaussian~\cite{fan2023lightgaussian}, PUP-GS~\cite{HansonTuPUP3DGS} across all evaluated scenes.

\textbf{Hardware Platform.}
All experiments are conducted on an NVIDIA Jetson AGX Orin (64GB), an embedded platform equipped with a 12-core ARM CPU, a 2048-core Ampere GPU, and two Deep Learning Accelerator (DLA) cores. Rendering throughput and accuracy are measured directly on-device to reflect realistic edge deployment conditions.

\subsection{Main Results}

Table~\ref{tab:main} reports scene-averaged FPS, PSNR, SSIM, and LPIPS on the NVIDIA Jetson AGX Orin. On Tanks \& Temples~\cite{tanks_and_temples} and Deep Blending~\cite{deepblending}, our renderer without culling is $1.32\times$ and $1.95\times$ faster than LightGaussian, respectively, while keeping PSNR within 0.25\,dB of 3DGS. With culling, the speedup increases to $2.46\times$ and $2.76\times$, at a PSNR cost of 2.18\,dB and only 0.28\,dB, respectively, indicating that opacity-based culling is particularly effective on dense indoor scenes. Compared with PUP-GS, our Culling high configuration is $1.19\times$ and $1.04\times$ faster at lower PSNR, whereas our renderer without culling attains 1.20\,dB higher PSNR on Tanks \& Temples. 

On Mip-NeRF 360~\cite{barron2022mipnerf360unboundedantialiased}, our renderer without culling achieves a $3.86\times$ speedup over 3DGS with a 1.09\,dB PSNR drop, and our Culling high configuration is $1.67\times$ faster than PUP-GS with a 1.94\,dB lower PSNR. The degradation is concentrated on indoor scenes with fine structural detail (Bonsai, Kitchen), where aliasing at $0.5\times$ rasterization is more perceptible, while Counter, Treehill, and Flowers show minimal quality loss (see supplementary material for per-scene results). 

\subsection{Ablation Study}
\label{sec:ablation}

Table~\ref{tab:culling_sweep} provides a full parameter sweep across both culling dimensions on the two Deep Blending~\cite{deepblending} scenes, confirming that the absolute opacity threshold is the more efficient lever for throughput gains.

\begin{table}[t]
\centering
\small
\setlength{\tabcolsep}{5pt}
\caption{Full culling parameter sweep on (a) DrJohnson and (b) Playroom (Deep Blending~\cite{deepblending}). \textbf{Bold} denotes the selected configuration (Culling high), which offers the best throughput--quality trade-off.}
\label{tab:culling_sweep}
\textit{(a) DrJohnson}\\[2pt]
\begin{tabular}{c@{\hspace{4pt}}c@{\hspace{4pt}}cccc}
\hline
Radius & Op.\ Small & Op.\ Abs. & FPS$\uparrow$ & PSNR$\uparrow$ & SSIM$\uparrow$ \\
\hline
\multicolumn{3}{c}{No Culling} & 70.0 & 28.74 & 0.892 \\
\hline
3.0 & 0.5 & 0.005 & 77.0 & 28.69 & 0.891 \\
\textbf{3.0} & \textbf{0.5} & \textbf{0.05} & \textbf{96.2} & \textbf{28.57} & \textbf{0.887} \\
3.0 & 0.7 & 0.05  & 96.5 & 28.54 & 0.886 \\
10.0 & 0.5 & 0.005 & 83.0 & 28.25 & 0.883 \\
12.0 & 0.7 & 0.01  & 89.0 & 27.79 & 0.873 \\
15.0 & 0.7 & 0.01  & 98.0 & 27.58 & 0.869 \\
\hline
\end{tabular}

\vspace{6pt}
\textit{(b) Playroom}\\[2pt]
\begin{tabular}{c@{\hspace{6pt}}c@{\hspace{4pt}}cccc}
\hline
Radius & Op.\ Small & Op.\ Abs. & FPS$\uparrow$ & PSNR$\uparrow$ & SSIM$\uparrow$ \\
\hline
\multicolumn{3}{c}{No Culling} & 79.0  & 29.72 & 0.899 \\
\hline
3.0 & 0.5 & 0.005 & 84.0  & 29.64 & 0.898 \\
3.0 & 0.7 & 0.005 & 90.0  & 29.60 & 0.898 \\
5.0 & 0.5 & 0.005 & 96.0  & 29.44 & 0.896 \\
\textbf{3.0} & \textbf{0.5} & \textbf{0.05} & \textbf{115.2} & \textbf{29.57} & \textbf{0.895} \\
10.0 & 0.5 & 0.005 & 108.0 & 29.10 & 0.891 \\
12.0 & 0.7 & 0.01  & 117.0 & 28.51 & 0.881 \\
\hline
\end{tabular}
\end{table}

To further isolate the individual impact of each culling dimension, we conduct an extensive parameter sweep. Table~\ref{tab:culling_sweep}(a) details the multi-dimensional sweep on the DrJohnson scene, varying both the scaling radius and the absolute opacity criteria. The empirical results indicate that purely expanding the radius threshold severely degrades visual fidelity (dropping to 27.58\,dB) without providing proportional throughput enhancements. Conversely, adjusting the absolute opacity threshold serves as a more efficient lever, yielding a 37.4\% frame rate boost while maintaining a high PSNR baseline.

A consistent behavioral pattern is observed in indoor environments with higher Gaussian density. As reported in Table~\ref{tab:culling_sweep}(b) for the Playroom scene, the joint optimization configuration of (3.0/0.5/0.05) strikes the most favorable trade-off, advancing the rendering speed to 115.2\,FPS with minimal artifacts ($-0.15$\,dB relative to no culling).

\subsection{System Resource Analysis}
Table~\ref{tab:power} compares system resource utilization between our renderer at full $1.0\times$ resolution and our heterogeneous pipeline with $0.5\times$ rasterization and DLA SR on the Tanks \& Temples Train benchmark~\cite{tanks_and_temples}. PWR denotes total board power consumption in watts, measured via \texttt{tegrastats} as the sum of GPU, CPU, memory, and peripherals. Rasterizing at 0.5$\times$ resolution reduces the number of rendered pixels by 4$\times$, while SR inference is executed on the DLA rather than the GPU, lowering overall system power draw. Our pipeline achieves $2\times$ higher throughput while simultaneously lowering system power consumption, yielding a $2.15\times$ improvement in energy efficiency measured in frames per watt.

\begin{table}[!t]
\centering
\small
\setlength{\tabcolsep}{4pt}
\caption{System resource comparison on Tanks \& Temples~\cite{tanks_and_temples} Train. Our renderer at $1.0\times$ resolution vs.\ $0.5\times$ rasterization with DLA SR.}
\label{tab:power}
\begin{tabular}{lccc}
\hline
Method & FPS$\uparrow$ & PWR.(W)$\downarrow$ & FPS/W$\uparrow$ \\
\hline
Ours ($1.0\times$) & 54.0 & 38.77 & 1.39 \\
\textbf{Ours ($0.5\times$ + DLA SR)} & \textbf{107.9} & \textbf{36.09} & \textbf{2.99} \\
\hline
\end{tabular}
\end{table}

Table~\ref{tab:renderer_power} further evaluates the energy efficiency of our low-level optimized renderer against the PyTorch-based reference across six scenes. Both renderers are throttled to the same target frame rate ($4$, $8$, and $12$\,FPS), and results are averaged over the conditions in which both reach the target. Our renderer consistently reduces system power consumption by an average of 32.1\% and improves energy efficiency by $1.5\times$ in joules per frame, owing to the elimination of framework overhead and persistent GPU buffer allocation.

\begin{table}[!t]
\centering
\small
\caption{Energy efficiency evaluation under matched FPS conditions on Tanks \& Temples (Train)~\cite{tanks_and_temples}, Deep Blending (DrJohnson)~\cite{deepblending}, and Mip-NeRF 360 (Room, Bonsai, Counter, Treehill)~\cite{barron2022mipnerf360unboundedantialiased}.}
\label{tab:renderer_power}
\resizebox{\linewidth}{!}{ 
\begin{tabular}{lcc}
\hline
Metrics & PyTorch (Ref.) & Ours (Low-level) \\
\hline
Avg. Power Reduction & Baseline & \textbf{32.1\%} \\
Energy Efficiency (J/frame) & $1.0\times$ & \textbf{1.5$\times$ Improvement} \\
\hline
\end{tabular}
} 
\end{table}
\section{Conclusion}
We present HeteroGS, a heterogeneous GPU--DLA pipeline for real-time 3D Gaussian Splatting on edge devices. By combining a low-level optimized renderer, a hardware-aware SR network executed on the DLA, and zero-copy buffer sharing, HeteroGS achieves concurrent GPU--DLA execution and significant throughput gains while maintaining competitive visual fidelity on Tanks \& Temples and Deep Blending. Two limitations remain: the SR model is trained per scene and requires retraining for unseen scenes, and the optimal culling threshold varies across scenes, motivating adaptive threshold selection. Nevertheless, HeteroGS shows that heterogeneous on-chip accelerators are a promising direction for real-time neural rendering on edge platforms.

\section{Acknowledgement}

This paper was supported by Korea Institute for Advancement of Technology(KIAT) grant funded by the Korea Government(MOTIR)(RS-2024-00406796, HRD Program for Industrial Innovation)

{
    \small
    \bibliographystyle{ieeenat_fullname}
    \bibliography{main}
}

\end{document}